\documentclass[final,3p,times,twocolumn]{elsarticle}

\usepackage{amssymb,amsmath,amsfonts,amsthm}
\usepackage{graphicx}
\usepackage{xcolor}
\usepackage{textcomp}
\usepackage{booktabs}
\usepackage[title]{appendix}
\usepackage[linesnumbered,ruled,vlined]{algorithm2e}
\usepackage{algpseudocode}
\usepackage{listings}
\usepackage{float}
\usepackage{multirow}
\usepackage{mathrsfs}
\usepackage[hyphens]{url}
\usepackage[hidelinks,breaklinks=true]{hyperref}
\usepackage{adjustbox}

\journal{Engineering applications of AI}

\begin{document}

\begin{frontmatter}



\title{Vision-Based Reinforcement Learning Framework for Real-Time Control of Extrusion\textcolor{black}{-Based Bioprinting}}

\author[inst1]{Usman Haider\fnref{fn:eq1}\corref{cor1}}
\ead{usman.haider@universityofgalway.ie}

\author[inst1]{Lukasz Szemet\fnref{fn:eq1}}

\author[inst2]{Daniel Kelly}

\author[inst2]{Vasileios Sergis}

\author[inst2]{Andrew C. Daly\fnref{fn:eq2}}

\author[inst1]{Karl Mason\fnref{fn:eq2}\corref{cor1}}
\ead{karl.mason@universityofgalway.ie}

\cortext[cor1]{Corresponding authors: Usman Haider; Karl Mason. Emails: usman.haider@universityofgalway.ie; karl.mason@universityofgalway.ie}

\affiliation[inst1]{organization={School of Computer Science, College of Science and Engineering},
  addressline={University of Galway},
  city={Galway}, postcode={H91 TK33}, country={Ireland}}

\affiliation[inst2]{organization={Biomedical Engineering, School of Engineering, College of Science and Engineering},
  addressline={University of Galway},
  city={Galway}, postcode={H91 TK33}, country={Ireland}}

\fntext[fn:eq1]{These authors contributed equally to this work.}
\fntext[fn:eq2]{These authors contributed equally to this work.}

\begin{abstract}
\textcolor{black}{Real-time control of extrusion-based bioprinting is important for achieving consistent print fidelity, reproducible strand geometry, and reliable construct fabrication. However, maintaining stable extrusion remains challenging because bioink flow can vary with material properties, nozzle geometry, mechanical imperfections, and environmental conditions.} In this work, we propose a segmentation-based reinforcement learning framework that integrates real-time visual perception with autonomous decision-making for closed-loop process control. A lightweight Convolutional Neural Network (CNN) is used to perform semantic segmentation on live video streams, enabling the extraction of deposition width as a compact state representation for reinforcement learning. Control policies are trained in simulation and deployed for real-time inference on embedded hardware. 
\textcolor{black}{The proposed framework is implemented and validated on an extrusion-based three-dimensional bioprinting system.} \textcolor{black}{Hardware validation involved six independent physical prints per experimental condition.} We benchmark multiple RL algorithms, including Q-learning, Proximal Policy Optimization (PPO), Twin Delayed Deep Deterministic Policy Gradient (TD3), and Soft Actor-Critic (SAC), and show that SAC achieves the best trade-off between accuracy, stability, and convergence speed. \textcolor{black}{Moreover, in the combined hardware experiments, SAC reduced mean absolute extrusion error by 45.9\% relative to the no-correction baseline, while the largest single-condition reduction was 49.4\% for TD3 under under-extrusion.} \textcolor{black}{These results demonstrate the feasibility of embedded vision-based RL closed-loop control for the tested bioprinting system.} The proposed RL-based control framework also performs competitively when compared against traditional \textcolor{black}{proportional and proportional-integral-derivative (PID) controllers} in simulation.
\end{abstract}







\end{frontmatter}


\section{Introduction}\label{sec1}
\textcolor{black}{Real-time control of extrusion-based bioprinting is challenging due to variability in bioink properties, nozzle geometry, mechanical response, and environmental conditions.} Such variability can compromise process stability, product quality, and reproducibility \cite{mi11110999, Straus2022}. Traditional open-loop control strategies, which fix process parameters in advance, cannot adapt to dynamic disturbances during operation. This creates a need for intelligent, adaptive control frameworks that maintain process consistency. 
\subsection{Data-Driven Approaches and Open-Loop ML Methods}
Data-driven and machine learning approaches have been explored to model and optimize process parameters in extrusion-based manufacturing. Prior work includes interpretable ML models for identifying influential features and optimization frameworks for improving throughput and consistency \cite{nadernezhad2022machine, shin2025machine}. However, to maintain quality, most workflows rely on manually tuning printing parameters and configurations \cite{WEBB20178, nadernezhad2022machine}, limiting their ability to adapt to mid-process variations. This manual process is not only labor-intensive and time-consuming but also unable to adjust to dynamic process variations. Real-time adaptability is especially critical for complex systems where material properties and environmental conditions change dynamically.


Despite these challenges, most current bioprinting systems still operate under an open-loop control strategy, in which extrusion parameters are fixed in advance and remain unchanged throughout printing. This lack of real-time feedback and correction significantly limits the robustness and adaptability of the process. Recent progress in embedded bioprinting platforms, such as the programmable handheld extrusion system by Wang et al. \cite{wang2024programmable}, further underscores the move toward adaptive, feedback-enabled printing architectures.

Ruberu et al. \cite{RUBERU2021100914} proposed a machine learning-based method using Bayesian Optimization to identify optimal parameters, partially addressing the challenge of parameter tuning. Similarly, Fu et al. \cite{fu2021evaluation} developed a tool to predict suitable printing parameters for different bioink formulations. While both methods improve the tuning process, they remain open-loop; parameters are predicted before printing and do not adapt to disturbances that arise during printing. Consequently, these methods remain vulnerable to mid-process fluctuations that can compromise print quality. Recognizing these limitations, Oleff et al. \cite{oleff2021process} highlighted the critical need for real-time monitoring and control in additive manufacturing. Their comprehensive review emphasized the importance of integrating in-situ imaging, real-time measurement, and closed-loop control systems. Moving toward such adaptive frameworks is essential to overcome the inherent variability and complexity of extrusion-based bioprinting and achieve consistent, high-fidelity prints.

\subsection{Closed-Loop and Vision-Based Control in Manufacturing}
Closed-loop control strategies have been investigated to improve process stability and quality in manufacturing systems. \textcolor{black}{Beyond additive manufacturing and bioprinting, machine vision has been widely used for industrial inspection, defect detection, and process monitoring. For example, image-based feature extraction has been used for timber defect detection \cite{hittawe2015timber}, while convolutional neural networks and one-class classifiers have been applied to abnormal event detection in video streams \cite{bouindour2017abnormal}. Similarly, underextrusion and overextrusion can be interpreted as abnormal process states detectable from visual data. However, unlike conventional vision systems focused on inspection or classification, the present framework converts segmented visual measurements into a continuous feedback signal for reinforcement learning-based extrusion control.} For instance, Gunasegaram et al. \cite{gunasegaram2024machine} review machine-learning-assisted in-situ adaptive control for metal AM, highlighting the increasing role of closed-loop AI systems. Brion and Pattison \cite{brion2022generalisable} combine a multi-head neural network for classifying printing parameters with a control loop that enables real-time detection and correction of errors in traditional 3D printing. Using a similar approach, Wang et al. \cite{WANG201883} developed a machine-learning-driven feedback system for liquid-metal jet printing that dynamically adjusted the drive voltage based on in-situ visual inspection of droplets to stabilize jetting. In a recent study, Chung et al. \cite{chung2022reinforcement} employed a reinforcement learning approach to optimize process parameters in additive manufacturing, demonstrating the viability of RL for closed-loop control and adaptive tuning. In the domain of bioprinting, Bonatti et al. \cite{IJB0443} implemented a vision-based controller that classified extrusion quality (under-, over-, or correctly extruded) using CNNs trained on side-view images. Building on this, Sergis et al. employed a bottom-mounted camera to capture the extrusion process from beneath a transparent print bed, allowing for a more direct observation of material deposition \cite{sergis2025situ}. This high-resolution continuous process monitoring was used to train CNNs to classify the extrusion process in real time, and a closed-loop extrusion control method was established to correct extrusion errors on the fly via flow rate adjustments \cite{bioprint_cnn}. Beyond traditional feedback, recent studies have begun incorporating adaptive and sensor-driven mechanisms into biofabrication. Han et al. introduced aspiration-assisted adaptive printing, which compensates for substrate motion \cite{han20243d}. Meanwhile, Sun et al. demonstrated imaging-guided stereolithography with real-time optical feedback \cite{sun2025imaging}. These approaches highlight the growing significance of computer vision in enabling closed-loop control. 
\textcolor{black}{
Although outside the extrusion-control domain, image-based defect detection studies using lightweight convolutional networks demonstrate the value of robust visual feature extraction under variable lighting and background conditions~\cite{kumar2024pothole}. This methodological capability is relevant to the present framework because reliable segmentation of deposited bioink is required before quantitative width measurements can be used for closed-loop
control.} \textcolor{black}{ Recent manufacturing studies also show that richer visual and temporal representations can improve detailed process understanding. Prior work on assembly activity recognition has combined RGB information with pose or hand-motion cues to improve fine-grained activity classification \cite{chen2024multivisual}. Related manufacturing assistant and human-robot collaboration systems have also integrated multiple visual and interaction cues with temporal analysis to support step recognition, operator feedback, and task execution  \cite{chen2025gaze, chen2022multimodalhrc}. These studies motivate future extensions of the current extrusion control framework to support richer temporal states and additional sensing modalities. In contrast, the present work focuses on a lightweight single-camera feedback loop, in which the segmented deposition width is used as an interpretable geometric state for embedded reinforcement-learning control.}


However, such classification-based feedback systems remain limited in their granularity and interpretability. They typically operate on discrete class labels and do not directly quantify geometric features, such as width or height, which are critical parameters for structural fidelity. Moreover, while these systems can handle certain mid-print variations, they are typically calibrated offline and lack continuous training, limiting their long-term adaptability to changes in material properties or environmental conditions. To address these challenges, recent research has begun exploring measurement-driven feedback systems that enable continuous adjustment of control variables based on real-time quantitative metrics.

\subsection{Reinforcement Learning for Adaptive Extrusion Control}
Reinforcement learning (RL) \cite{sutton2018reinforcement} offers a natural extension to these efforts by enabling agents to learn optimal control strategies through interaction with the environment. Unlike traditional ML approaches that rely on predefined mappings or offline tuning, RL can adapt policies dynamically based on continuous feedback. Wang et al. \cite{wang2023} applied deep RL to compensate for diffusion errors in digital light processing (DLP) 3D printing, demonstrating improved performance in simulated scenarios. Kim and Park \cite{kim2023highly} combine a deep learning approach for defect identification with RL to optimize parameters for each print layer and correct detected faults. Piovarci et al. \cite{piovarci2022} further showed the feasibility of sim-to-real transfer, training an RL agent to control printhead movement in a direct ink writing (DIW) system and successfully deploying it on physical hardware. However, these studies do not incorporate real-time control of the extrusion rate based on visual measurements. More importantly, to our knowledge, RL has not yet been applied to \textit{bioprinting control}, where the complex behavior of bioinks, sensitivity to shear stress, and print-time variability pose unique challenges to robust control.



To address this gap, we developed a vision-based reinforcement learning framework for real-time control of extrusion processes. \textcolor{black}{Unlike prior vision-based closed-loop extrusion controllers that primarily use image classification to assign the process to discrete quality classes, the proposed framework uses semantic segmentation to extract a continuous geometric measurement of the deposited filament. This width measurement is then used directly as the state input to a reinforcement learning controller, which outputs continuous extrusion corrections during printing. The main methodological distinction is therefore the coupling of quantitative visual measurement with learned continuous control, rather than class-based detection followed by manually defined correction rules. In addition, the trained policy and segmentation model are deployed on embedded hardware, enabling sensing, decision-making, and actuation to run on the same controller without an external workstation. \textcolor{black}{The distinction from established adaptive-control frameworks, therefore, lies not in replacing classical feedback principles, but in how continuous vision-derived geometric information is incorporated directly into a learned embedded control policy for extrusion adjustment.} The main contribution is the integration of quantitative visual feedback with learned continuous extrusion control on embedded hardware. By combining semantic segmentation, deposition width estimation, and reinforcement learning, the framework enables autonomous extrusion adjustments during physical printing.}

\subsection{Contributions of This Work}

The main contributions of this work are summarized as follows:
\textcolor{black}{
\begin{itemize}
\item We formulate a vision-and-reinforcement-learning control framework in which segmentation-derived deposition width serves as a continuous feedback state for extrusion correction.
\item We move beyond discrete image classification and rule-based correction by learning continuous extrusion control policies that adjust the extrusion factor during printing.
\item We develop an embedded implementation in which image segmentation, width estimation, RL inference, and G-code correction run on the printer controller.
\item We evaluate multiple RL algorithms in simulation and on physical extrusion bioprinting hardware, comparing their accuracy, convergence, and fault recovery behavior.
\item We validate the system under induced over- and under-extrusion scenarios and report improvements in width accuracy and tolerance-zone performance relative to uncontrolled printing.
\end{itemize}
}

\section{MATERIALS AND METHODS}

This section outlines the methodologies and technical approaches used to develop a vision-based reinforcement learning framework for real-time adaptive control of extrusion processes. The proposed framework integrates perception, decision-making, and actuation into a unified pipeline to maintain a consistent deposition width across varying process conditions. The system dynamically adjusts G-code extrusion values in response to real-time feedback from a vision-based segmentation module. The aim is to maintain consistent deposition width under varying conditions by learning policies that counteract process uncertainty, material inconsistency, and environmental disturbances. 

\begin{figure*}[t]
    \centering
    \title{Computer Vision - Assisted Reinforcement Learning in Bioprinting}
    \includegraphics[width=\textwidth]{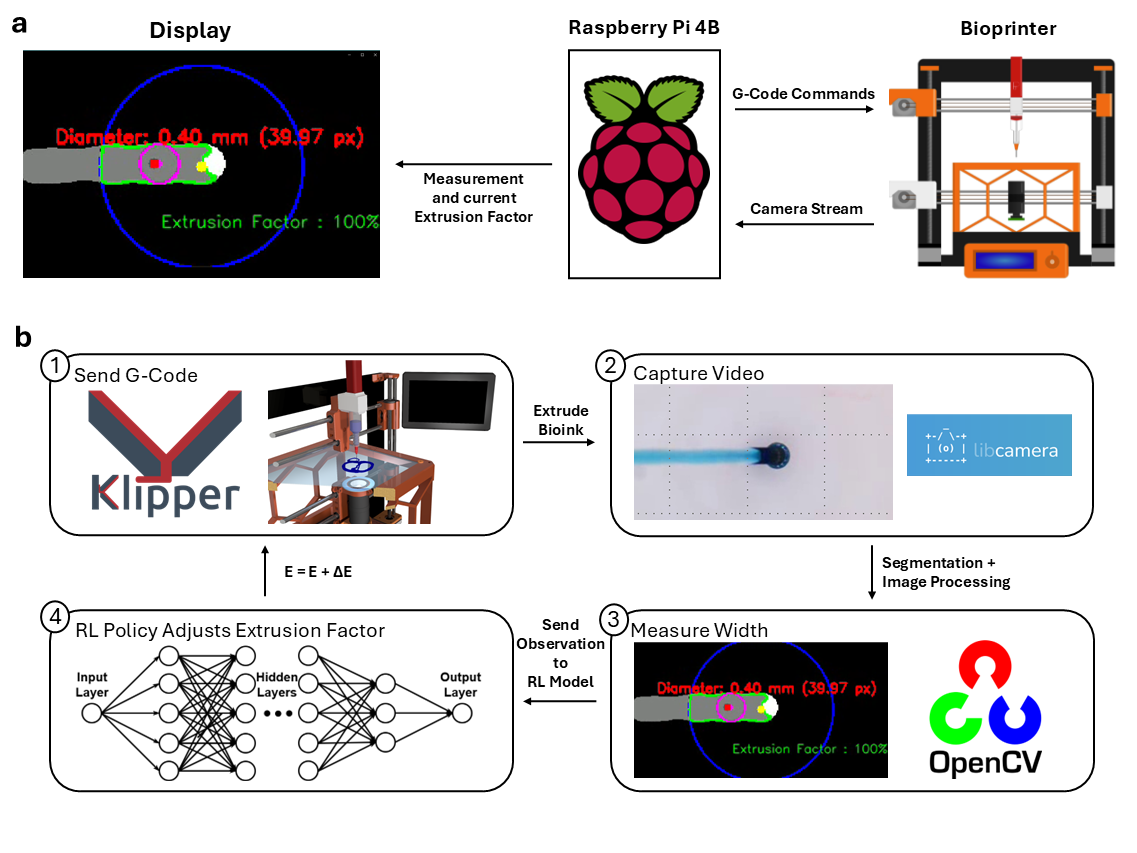}

    \caption{\textcolor{black}{Overview of the embedded vision and reinforcement learning control system. 
    (a) Deployment of the control framework on the bioprinter hardware. 
    (b) Closed loop workflow, where G code commands are sent to the printer, video frames are captured, deposited ink is segmented, width is measured, and the reinforcement learning agent updates the extrusion factor.}}

    \label{fig:rl_framework}
\end{figure*}
Figure~\ref{fig:rl_framework} illustrates the RL-based framework designed for adaptive control. The core of the framework is a policy neural network implemented as a multi-layer perceptron that generates actions from observations constructed from segmentation-derived deposition-width measurements. The selected action represents an adjustment $\Delta E$ to the original extrusion value, yielding a modified G-code command (\texttt{E + $\Delta$E}). This adjustment is applied in real time to the 3D printer, with a mounted camera capturing images of the ongoing print process. These images are processed through a segmentation module to evaluate print quality and construct updated observations, thereby closing the control loop. This vision-guided control approach enables adaptive extrusion with improved deposition accuracy and material fidelity.

\subsection{Bioprinting Platform Architecture}

The bioprinting platform used in this study is based on a Cartesian kinematic system, employing a bed-slinger configuration in which the extruder head moves along the X and Z axes while the build platform moves along the Y axis. Material extrusion is performed using a progressive cavity pump capable of handling viscous bioinks. Motion is controlled via G-code commands transmitted over a serial interface to the Klipper firmware. 
A Pi Camera module is mounted beneath the transparent print bed to capture a continuous bottom-up view of the extrusion process. Video frames are captured at 30 FPS and processed in real time to extract deposition width, which is used as feedback for the RL agent. Based on the deviation from a predefined target width, the agent calculates an adjustment to the extrusion factor, which dynamically scales the extrusion command in the G-code stream. \textcolor{black}{ This feedback mechanism aims to reduce deposition-width deviations by adjusting extrusion in response to measured geometric errors.}

\subsection{Software Stack and System Integration}

The entire system was designed as a modular AI-driven real-time control pipeline that integrates data acquisition, perception, decision-making, and actuation. The core software stack is implemented in Python, leveraging widely used open-source libraries for each module. The architecture consists of four tightly coupled AI and control components: 
\begin{enumerate}
    \item Image acquisition and preprocessing,
    \item Vision-based ink width estimation using deep learning-based segmentation,
    \item Reinforcement learning-based control,
    \item Extrusion control via a motor driver.
\end{enumerate}

The camera streams video at 30 FPS with a resolution of 640×480 pixels. Frames are captured using the OpenCV library and passed to a lightweight segmentation model optimized for low-latency embedded inference.

The segmentation output is post-processed in real time to compute the average extruded ink width along the deposition path. This measurement is then passed to the RL control module, which calculates a continuous control action to adjust the extrusion rate in real time. 

\subsection{Simulation Environment for Reinforcement Learning}

\textcolor{black}{
To enable safe and efficient policy learning prior to deployment, we developed a simulation environment that approximates the bioprinting platform's extrusion dynamics. The environment was implemented using the PyBullet physics engine \cite{coumans2021} and models a nozzle depositing material along predefined planar paths. The deposited line width is governed by the extrusion factor, while stochastic disturbances emulate variations in flow rate, mechanical response, and nozzle backpressure.}
\textcolor{black}{
The agent observes the current deposition width relative to the target width and outputs an action that adjusts the extrusion factor. The reward penalizes deviations between the measured and target widths. Training was performed across multiple episodes with randomized initial extrusion conditions and disturbance profiles, allowing the agent to learn recovery behavior under both under- and over-extrusion. Domain randomization was applied to the extrusion delay and the flow response to improve transferability to hardware \cite{tobin2017domain}.
}

\textcolor{black}{Training proceeds over multiple episodes, each consisting of simulated print paths generated from G code commands. During training, the agent observes the measured deposition width relative to the target width and outputs a corrective adjustment to the extrusion factor. In the curriculum setting, the target width is varied across predefined values, allowing the policy to learn corrective behavior across different deposition conditions. The simulator provides a controlled geometric approximation of the extrusion process, in which deposited width is determined by the commanded extrusion value and the selected extrusion scaling factor. The simulation environment was therefore used as a pre-training stage.}

The training pipeline was implemented using Stable Baselines3~\cite{stable-baselines3}. We evaluated Q-learning, PPO, SAC, and TD3 to compare discrete- and continuous-control approaches. After training, the best-performing policies were exported for embedded inference on the physical bioprinter.


\subsection{Segmentation and Image Processing}
\label{sec:segmentation}

Images of the extruding bioink are captured by a camera mounted beneath the glass printing platform, enabling real-time geometric feedback for closed-loop control. \textcolor{black}{The perception module used in this study is the MobileNetV3Small FPN architecture evaluated in our previous segmentation study~\cite{haider2025biolite}. This architecture is distinct from the BioLite U Net model proposed in that study. The segmentation metrics and embedded inference latency reported in Table~\ref{tab:segmentation_performance} correspond specifically to MobileNetV3Small FPN.} The model is based on the Feature Pyramid Network architecture~\cite{lin2017feature} with a MobileNetV3Small encoder~\cite{MobileNetV3}. The model segments each bottom-view frame into three classes: nozzle, deposited bioink, and background. This segmentation step is an integral part of the proposed controller because the segmented bioink mask is converted into a deposition-width measurement, which is used directly as the visual feedback state for the reinforcement learning policy. \textcolor{black}{Thus, while the segmentation model itself originates from our prior work, the present study extends its use by integrating the segmented output with quantitative deposition-width estimation and reinforcement-learning-based closed-loop extrusion control.}


\textcolor{black}{In order to characterize the perception component used in this control framework, the MobileNetV3Small FPN model was trained and evaluated using a manually annotated dataset of 787 RGB images collected during bioprinting. The dataset contains the three semantic classes required for the control loop: nozzle, deposited bioink, and background. The model achieved a mean Intersection over Union of 91.68\%, a Dice score of 95.52\%, and a pixel accuracy of 99.42\% on the held-out test set. On Raspberry Pi 4B, embedded inference required 260.9 ms per frame, which is below the 0.5 s control interval used in the hardware experiments. These results indicate that the perception module provides sufficiently accurate and timely segmentation for width-based feedback control. A summary of the segmentation performance is provided in Table~\ref{tab:segmentation_performance}.}\\
\begin{table}[!htbp]
\centering
\begingroup
\color{black}
\caption{Segmentation performance of the MobileNetV3Small FPN perception module used for width estimation in the present control framework.}
\label{tab:segmentation_performance}
\begin{adjustbox}{width=0.5\textwidth}
    
\begin{tabular}{lc}
\hline
Metric & Value \\
\hline
Dataset size & 787 RGB images \\
Segmentation classes & Nozzle, bioink, background \\
Model & MobileNetV3Small FPN \\
Mean Intersection over Union & 91.68\% \\
Dice score & 95.52\% \\
Pixel accuracy & 99.42\% \\
Embedded inference time & 260.9 ms per frame \\
Embedded device & Raspberry Pi 4B \\
\hline
\end{tabular}
\end{adjustbox}

\endgroup
\end{table}
After segmentation, the extracted ink mask is converted into a quantitative geometric value directly used by the reinforcement learning controller. An image processing pipeline built with OpenCV \cite{opencv} identifies and quantifies the most recently deposited material within a central circular region of interest (ROI). Inside this ROI, a contour of the extruded ink is detected. The width is then computed by fitting the largest inscribed circle within the contour, using a distance transform. The diameter, initially in pixels, is converted to millimeters using a pre-calibrated pixel-to-millimeter ratio. The output includes both the numerical width measurement and a visual overlay of the analysis.

\subsection{Reinforcement Learning Framework}

To handle process variability and maintain consistent deposition width, an RL agent was implemented. This agent adjusts the extrusion rate by learning control policies through interaction with a simulated environment, formulated as a Markov Decision Process \cite{sutton2018reinforcement}.

\textbf{State Space (S):}
\textcolor{black}{At each control step, the agent receives a compact numerical description of the current extrusion condition. This state is defined as the ratio between the measured deposition width \(w_t\), obtained from the segmentation and image processing pipeline, and the desired target width \(w_{\mathrm{target}}\):}
\begin{equation}
    s_t = \frac{w_t}{w_{\mathrm{target}}}.
\end{equation}

\textcolor{black}{This normalized state has a direct physical interpretation. A value of \(s_t < 1\) indicates that the deposited line is narrower than desired, corresponding to underextrusion. A value of \(s_t > 1\) indicates that the deposited line is wider than desired, corresponding to over-extrusion. A value close to \(1\) indicates that the measured width is close to the target. This formulation allows the same policy structure to be used across different target widths because the controller observes proportional width error rather than an absolute width value.}
\textcolor{black}{The scalar width ratio was selected as a compact and interpretable state for the first embedded deployment because it reduces computational cost and directly relates to geometric quality. However, it does not fully capture the extrusion dynamics, including nozzle pressure, material relaxation, delayed responses, or previous control actions.}

\textbf{Action Space (A):}
\textcolor{black}{The action represents the corrective change that the controller applies to the extrusion factor. Increasing the extrusion factor increases the amount of material deposited, while decreasing it reduces it. For the discrete Q-learning controller, the agent selects one of seven predefined actions: a small, medium, or large increase in the extrusion factor; a small, medium, or large decrease in the extrusion factor; or no change. For the continuous-control algorithms PPO, SAC, and TD3, the policy outputs a continuous adjustment $\Delta E_t$. The extrusion factor used for the subsequent G-code command is updated. The updated extrusion factor is then bounded to the range $0.2$--$2.5$ before being applied to the printer to prevent commands that could produce physically unsafe or unrealistic extrusion rates.}

\textbf{Reward Function ($\mathcal{R}$):} The reward is defined as:
\begin{equation}
    r_t = -|w_t - w_{\text{target}}|
\end{equation}

This negative absolute error formulation encourages width accuracy by minimizing deviation from the target.
\textcolor{black}{The reward formulation was intentionally kept simple to directly align the learning objective with the primary geometric control target: minimizing deposition width error. This choice also avoids introducing additional weighting coefficients that would require manual tuning during the framework's initial hardware validation. However, the current reward does not explicitly penalize rapid changes in the extrusion factor, temporal width variation, or material use. These factors may affect smoothness and stability during physical printing.} 

\textcolor{black}{For the additional simulation ablation study, we also evaluated a short history state and a smoothness-aware reward variant to assess whether temporal feedback and action regularity could improve simulated control stability. These ablations were used to analyze controller design choices and were not used to replace the hardware validation protocol.}

Agents were trained using a simulation developed in the Gymnasium framework \cite{towers2024gymnasium}, which modeled bioprinting variability by adding stochastic noise to the extruded volume. A 5\% chance of higher noise events simulated irregular disturbances.

The estimation of $w_t$ was performed using a segmentation pipeline that extracted the extrusion trace from rendered simulation frames. This feedback was embedded within the RL loop, coupling perception and control.

The complete closed-loop training process, including environment interaction, segmentation-based feedback, reward computation, and policy updates, is outlined in Algorithm~\ref{alg:rl_segmentation}.

\begin{algorithm}[htbp]
\caption{RL-Based Extrusion Control with Segmentation-Based Width Feedback}
\scriptsize
\label{alg:rl_segmentation}
\KwIn{G-code path $G = \{(X_1, Y_1), ..., (X_n, Y_n)\}$, target width $w_{\text{target}}$, pixel-to-mm scale $s$}
\KwOut{Trained policy $\pi_\theta$}

Initialize environment $E$, policy $\pi_\theta$, segmentation model $M$, and replay buffer $D$\;

\For{each episode $= 1$ to $N$}{
    Reset environment $E$\;
    
    \For{each command $(X_t, Y_t)$ in $G$}{
        Observe state $s_t$ from $E$\;
        
        Select action $a_t \leftarrow \pi_\theta(s_t)$ \tcp*{Adjust extrusion rate}
        
        Execute $a_t$ at $(X_t, Y_t)$ in environment\;
        
        Render simulation and capture image $I_t$\;

        \tcc{Segmentation-Based Width Estimation}
        Apply segmentation model $M$ on $I_t$ to obtain ink mask $M_t$\;

        Define circular region of interest (ROI) centered below the nozzle\;

        Extract extruded region within ROI from $M_t$\;

        Apply distance transform on the ink region to compute the inscribed radius $r_p$\;

        Compute width in mm: $w_t \leftarrow 2 \cdot r_p \cdot s$\;

        \tcc{Reward and Policy Update}
        Compute reward: $r_t \leftarrow -|w_{\text{target}} - w_t|$\;

        Observe next state $s_{t+1}$\;

        Store transition $(s_t, a_t, r_t, s_{t+1})$ in $D$\;

        Update policy $\pi_\theta$ using PPO/SAC/TD3 with buffer $D$\;
    }
}
\Return{$\pi_\theta$}
\end{algorithm}

We evaluated four RL algorithms: Q-learning, PPO, SAC, and TD3 \cite{watkins1992, PPOschulman2017, SAChaarnoja2018, TD3fujimoto2018}. This allowed comparisons between value-based (Q-learning) and policy-based (PPO, SAC, TD3) methods, as well as between discrete and continuous actions. Deep RL models were optimized with Optuna \cite{optuna} for hyperparameter tuning.

\subsection{Sim-to-Real Transfer and Deployment}

After training in the simulation environment, the learned control policy was deployed onto the physical bioprinting system. The policy, initially trained with the Stable-Baselines3 framework, was deployed to a Raspberry Pi 4B for real-time inference. The segmentation module processes incoming frames to estimate deposition width, which is then used to construct the current state supplied to the policy network. At each control step, the policy outputs a corrective extrusion adjustment $\Delta E_t$. This adjustment is added to the extrusion factor applied at the preceding control step, and the resulting updated extrusion factor is used to scale the subsequent G-code extrusion command.

\textcolor{black}{The camera acquired video at 30 frames per second, while the control policy was executed at 2 Hz, corresponding to one extrusion factor update every 0.5 s. This lower control rate was selected because the extruded material's physical response is slower than the camera's acquisition rate. Updating the extrusion factor at every image frame can issue a new correction before the effect of the previous command is visible in the deposited material.}

\begin{table}[ht]
\centering
\textcolor{black}{
\caption{Timing and computational characteristics of the embedded hardware deployment.}}
\label{tab:embedded_timing}
\begingroup
\color{black}
\begin{adjustbox}{width=0.45\textwidth}
\begin{tabular}{ll}
\hline
Component & Reported value \\
\hline
Embedded platform & Raspberry Pi 4B \\
Camera acquisition rate & 30 frames per second \\
Control update rate & 2 Hz \\
Control interval & 0.5 s \\
Segmentation model & MobileNetV3Small FPN \\
Segmentation inference time & 260.9 ms per frame \\
Segmentation parameters & 1.53 M \\
Segmentation FLOPs & 2.98 G \\
Policy inference & Lightweight multilayer perceptron \\
Extrusion factor bounds & 0.2 to 2.5 \\
External computing resources & None \\
\hline
\end{tabular}
\end{adjustbox}
\endgroup
\end{table}


In the hardware implementation, the policy outputs a corrective change $\Delta E_t$ to the current extrusion factor. The updated extrusion factor is rounded and bounded before being applied to subsequent G-code extrusion commands:
\begin{equation}
\Delta E_t = \pi_{\theta}(s_t),
\end{equation}
\begin{equation}
E_t =
\operatorname{clip}
\left(
\operatorname{round}
\left(
E_{t-1} + \Delta E_t,\,2
\right),
\,0.2,\,2.5
\right).
\end{equation}
The clipping bounds constrain the resulting extrusion factor to the range $0.2$--$2.5$, preventing commands that could produce physically unsafe extrusion rates or damage the system. Thus, the learned policy determines the incremental correction $\Delta E_t$, while the deployment code updates the current extrusion factor and enforces the actuator
safety limits. During hardware deployment, policy updates were applied at a lower rate than camera acquisition, and unreliable width estimates triggered conservative fallback behavior. 




\section{Results}\label{sec2}
\textcolor{black}{Before evaluating closed-loop control, we verified that the perception module provided accurate segmentation for downstream width estimation. As summarized in Table~\ref{tab:segmentation_performance}, the segmentation model achieved high agreement with manual annotations, supporting its use as the visual feedback component of the reinforcement learning controller.}

\subsection{Overview of the Vision-Based RL Extrusion Control System}
We developed a continuous, measurement-driven control loop that relies on precise geometric feedback from the extrusion process. A camera mounted beneath the transparent print bed continuously captures the deposition process as shown in Figure~\ref{fig:rl_framework}a,b. A segmentation model extracts real-time measurements of width, which are fed into an RL agent that dynamically adjusts the material extrusion rate (Figure~\ref{fig:rl_framework}a,b). \textcolor{black}{This allows the system to adjust extrusion in response to measured width deviations under the tested conditions.} This approach builds on a prior CNN-based closed-loop framework \cite{bioprint_cnn}, which classified extrusion quality into discrete categories (e.g., under, over, or good extrusion). While effective, this system provides only coarse measurements of extrusion quality and therefore lacks explainability within the control loop. By contrast, this method offers quantitative, explainable measurements that directly inform control decisions. 

\textcolor{black}{Another contribution is the integration of a lightweight segmentation pipeline that extracts quantitative deposition-width measurements from live camera frames for embedded control.} In \cite{bioprint_cnn}, all inference was performed on an external PC, limiting deployability and responsiveness. Here, inference and control operations are executed entirely on embedded hardware, with the segmentation model and reinforcement learning agent running in real time. This enables cost-effective, self-contained deployment without reliance on external computing resources. 
\begin{figure*}[htbp]
    \centering
    \title{Performance Comparison of RL Algorithms for Extrusion Control}
    \includegraphics[width=\textwidth]{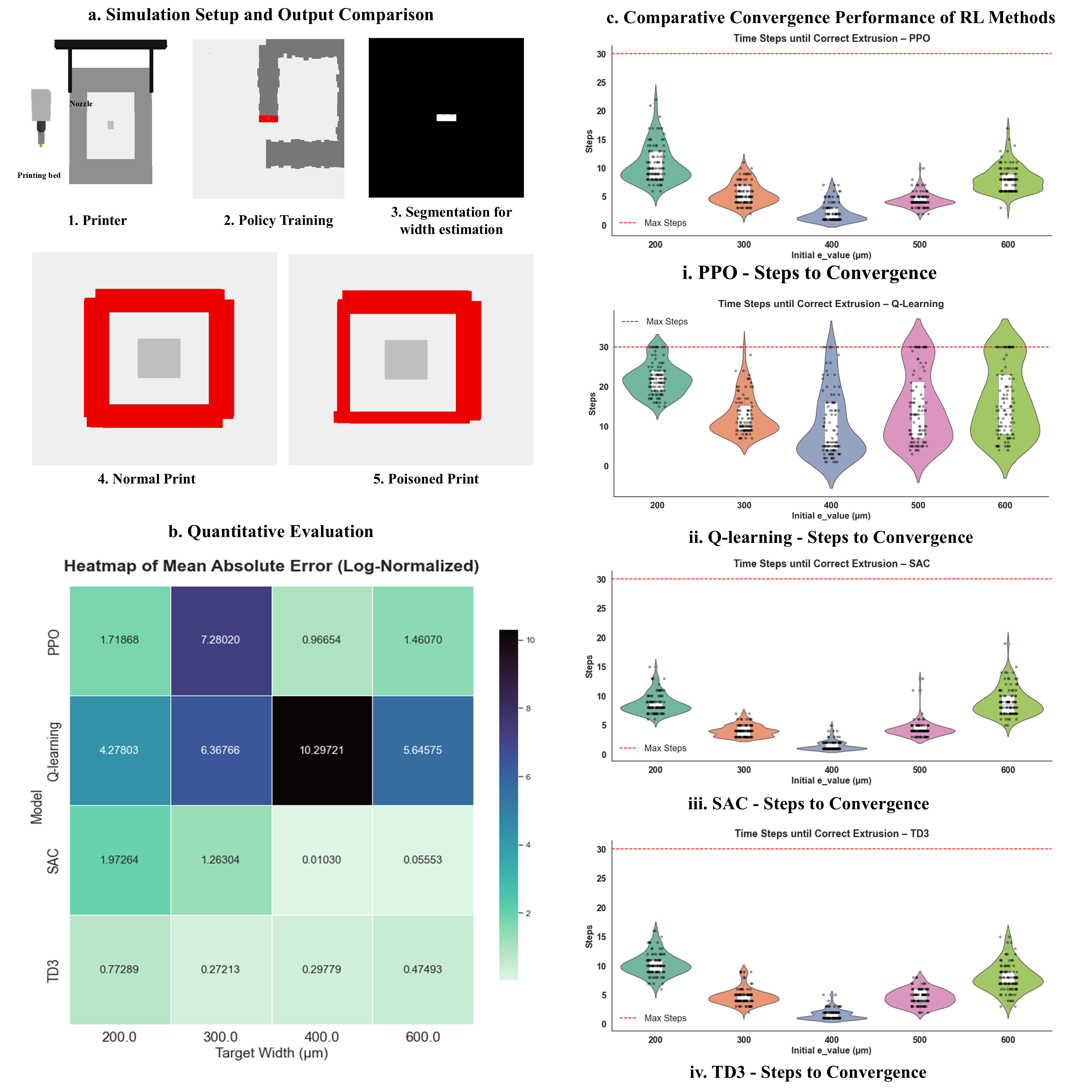}
        \caption{\textcolor{black}{Simulation-based comparison of reinforcement learning controllers for extrusion control. (a) Target and deposited extrusion paths. (b) Mean absolute error across target widths. (c) Convergence behavior from different initial extrusion values.}}
    \label{fig:simulation_results}
\end{figure*}
\subsection{Simulation-Based Evaluation of Reinforcement Learning Agents}
Next, we focused on establishing the intelligent extrusion control framework. We began by creating a simulation environment to train the RL agents using reward values. The reward is calculated based on the estimated width of the deposited material, obtained through image segmentation. The reward function was formulated to penalize deviations from the target deposition width:
\[
r_t = -\lvert w_t - w_{\mathrm{target}} \rvert,
\]
where \( w_t \) is the deposition width at time \( t \) and \( w_{\mathrm{target}} = 400\,\text{$\mu m$} \). 

The target width was selected to match the inner diameter of the nozzle tip used in all experiments, representing the nominal deposition width under ideal printing conditions. This shaped reward enables learning in an environment with non-differentiable visual feedback, allowing the agents to minimize deviations effectively. Figure~\ref{fig:simulation_results} illustrates the simulated bioprinting environment and the comparative performance of four RL agents: Proximal Policy Optimization (PPO) \cite{PPOschulman2017}, Q-learning (Q-lr) \cite{watkins1992}, Soft Actor-Critic (SAC) \cite{SAChaarnoja2018}, and Twin Delayed Deep Deterministic Policy Gradient (TD3) \cite{TD3fujimoto2018}.

Figure~\ref{fig:simulation_results}a presents a schematic of the bioprinting setup used in the simulation. The nozzle deposits material along predefined paths relative to a stationary print bed. A camera captures the printing process in real-time, and binary segmentation (top-center image) is applied to extract the width of the extruded material. This segmentation helps train the RL policy by providing width feedback during reward calculation. On the right, the target print pattern is displayed alongside the perturbed result generated by the policy, visualizing the performance deviation.

Figure~\ref{fig:simulation_results}b provides a quantitative comparison of performance via a heatmap of log-normalized Mean Absolute Error (MAE) values for each model-width pair. The MAE is calculated as:

\begin{equation}
    \text{MAE} = \frac{1}{N} \sum_{i=1}^{N} \left| w_{\text{target},i} - w_{\text{actual},i} \right|,
\end{equation}

where $w_{\text{target},i}$ is the desired width, $w_{\text{actual},i}$ is the measured width from segmentation, and $N$ is the number of measurements. Lower MAE values indicate higher control accuracy. This experiment provides an initial, idealized visual simulation comparison of RL algorithms, while the controller benchmark in Section 3.3 evaluates classical and learning-based controllers in a delayed, noisy simulation setting with disturbance events.

The evaluation was conducted across target widths of 200-600 $\mu m$, spanning the practical operating range of a 400 $\mu$m nozzle and intentionally covering both under- and over-extrusion scenarios. SAC achieves the lowest error, with mean absolute errors (MAE) of 0.01 $\mu m$ at 400 $\mu m$ and 0.055 $\mu m$ at 600 $\mu m$. TD3 follows closely, maintaining consistently low errors across all widths (0.27-0.77 $\mu m$). By contrast, Q-learning shows the highest error at 400 $\mu m$ (10.29 $\mu m$) and demonstrates poor consistency across the full width range. PPO performs moderately well, with a relatively low error at 400 $\mu m$ (0.96 $\mu m$) but a noticeable spike at 300 $\mu m$ (7.2 $\mu m$). \textcolor{black}{The very small MAE values obtained in this experiment are numerical results from the idealized geometric screening simulator and should not be interpreted as physical measurement resolution or as expected hardware accuracy. In this simulation, deposited width is governed by a simplified geometric relationship between the commanded extrusion and rendered deposition. Accordingly, the results in Figure~2 are used only for initial algorithm screening across target widths. The delayed-and-noisy controller benchmark reported in Table~3 is used for the simulation-to-hardware comparison in Section~3.4.} Overall, SAC demonstrates superior precision at mid-range widths, while TD3 provides the most stable performance across the full range of target widths. Q-learning and PPO, by contrast, exhibit greater variability and diminished robustness, particularly at critical mid- and higher-range flow rates.

To assess the convergence efficiency and stability of each control algorithm, the violin plots in Figure~\ref{fig:simulation_results}c visualize the distribution of steps required to reach the target extrusion width (400\,$\mu$m) across varying initial extrusion values ($e\_value \in \{$200, 300, 400, 500, 600$\}\,\mu$ m). Each violin plot combines a boxplot (for median and interquartile range) with a kernel density estimation of the step distribution across multiple runs. The red dashed line marks the maximum allowable number of steps before failure, providing a visual threshold for distinguishing successful convergence from failure.

SAC exhibits the most desirable convergence behavior across all initial conditions. Its violin plots are consistently narrow and centered on low step counts (typically between 3 and 7), especially for $e\_value = 400\,\mu$m. This indicates both rapid convergence and low variance, suggesting robust control and resilience to initialization. TD3 exhibits similarly favorable performance, with tight distributions that remain well below the failure line. However, its step counts are marginally higher than SAC's, reflecting smoother yet slightly slower dynamics. In contrast, PPO demonstrates broader, more variable step distributions, particularly at extreme $e\_value$ values (200 and 600\,$\mu$m), where several runs approach or exceed the failure threshold. This variability reflects PPO's moderate sensitivity to initialization and occasional instability.

Q-Learning performs the worst among the four algorithms. Its violin plots are wide, highly variable, and often skewed toward the failure boundary. Even near the optimal $e\_value = 400\,\mu$m, the convergence step distribution is dispersed and slow. This behavior indicates inefficient exploration and weak generalization, stemming from the algorithm’s tabular representation and comparatively coarse discrete action formulation. Overall, the violin plots in Figure~\ref{fig:simulation_results}c emphasize the superior convergence speed and stability of SAC, followed by the robust but slower TD3, while PPO and Q-Learning demonstrate reduced reliability under varied initial conditions.

In summary, SAC achieves the strongest overall performance and the best balance between precision and rapid convergence. TD3 offers comparable accuracy, smoother responses, and greater tolerance to parameter variation, making it a reliable alternative. PPO and Q-learning perform reasonably but remain less stable and slower under changing conditions. 
\subsection{Simulation-Based Classical Controller and Ablation Analysis}
\textcolor{black}{To assess whether the learned control policies provide benefits beyond conventional feedback control, we added a simulation-based comparison with proportional and PID controllers. All controllers were evaluated in the same simulated extrusion environment using the same target width, action limits, process delay, sensor noise, and disturbance settings.}\textcolor{black}{ The additional delayed and noisy simulation benchmark focused on the continuous-action RL controllers (PPO, SAC, and TD3). Q-learning, which uses seven discrete extrusion adjustment actions, was evaluated in the initial simulation and hardware experiments but was not included in this additional benchmark.}

\textcolor{black}{As shown in Table~3, all closed-loop controllers substantially reduced width error compared with the no-correction baseline, confirming that feedback control provides a strong benefit in the simulated extrusion environment. The proportional controller achieved the lowest MAE, reducing error from $200.04 \pm 0.31~\mu$m to $5.34 \pm 0.34~\mu$m, while PID also produced low average error with an MAE of $6.61 \pm 0.16~\mu$m. The reinforcement learning controllers were competitive across the remaining control metrics. In particular, SAC with the smoothness aware reward achieved an RMSE of $9.69 \pm 0.22~\mu$m, which was comparable to proportional control at $9.70 \pm 0.27~\mu$m. SAC variants also achieved high percentages of measurements within the $\pm 5\%$ tolerance zone, with the SAC ratio state reaching $99.04\%$ and SAC with the smoothness aware reward reaching $98.96\%$. These results suggest that classical controllers serve as effective baselines, while SAC offers competitive performance and additional flexibility for learned policy design.}
\textcolor{black}{
Action variation ($\Delta$action) is defined as the mean absolute change between consecutive controller outputs,
$\Delta\mathrm{action}=\frac{1}{T-1}\sum_{t=2}^{T}|a_t-a_{t-1}|$, and is used as an indicator of control smoothness.
}

\begin{table}[!htbp]
\centering
\color{black}
\scriptsize
\setlength{\tabcolsep}{3.5pt}
\caption{Simulation-based comparison of classical controllers, reinforcement learning controllers, and SAC ablation variants. MAE and RMSE are reported as mean $\pm$ standard deviation. Tolerance percentage, steps to tolerance, and action variation are reported as mean values. \textcolor{black}{WTC denotes the state comprising measured width, target width, and extrusion command. Steps denotes the mean number of simulation steps required for the deposition width to enter the target tolerance range.}}
\label{tab:controller_ablation}
\begin{adjustbox}{width=0.5\textwidth}

\begin{tabular}{lccccc}
\hline
Controller & MAE ($\mu$m) & RMSE ($\mu$m) & $\pm 5\%$ (\%) & Steps & $\Delta$ action \\
\hline
No correction & $200.04 \pm 0.31$ & $200.06 \pm 0.31$ & $0.00$ & $120.00$ & $0.0000$ \\
Proportional & $5.34 \pm 0.34$ & $9.70 \pm 0.27$ & $97.25$ & $1.00$ & $0.0291$ \\
PID & $6.61 \pm 0.16$ & $17.09 \pm 0.25$ & $94.71$ & $2.90$ & $0.0170$ \\
SAC, ratio & $8.23 \pm 0.11$ & $11.81 \pm 0.17$ & $99.04$ & $1.00$ & $0.0510$ \\
SAC, WTC & $7.85 \pm 0.18$ & $11.47 \pm 0.21$ & $98.92$ & $1.25$ & $0.0242$ \\
SAC, history & $7.32 \pm 0.11$ & $10.50 \pm 0.19$ & $98.88$ & $1.30$ & $0.0222$ \\
SAC, smooth reward & $6.16 \pm 0.20$ & $9.69 \pm 0.22$ & $98.96$ & $1.25$ & $0.0186$ \\
PPO & $21.59 \pm 0.21$ & $22.44 \pm 0.21$ & $32.25$ & $1.00$ & $0.0182$ \\
TD3 & $9.19 \pm 0.19$ & $12.12 \pm 0.19$ & $98.21$ & $2.05$ & $0.0177$ \\
\hline
\end{tabular}
\end{adjustbox}
\end{table}
\textcolor{black}{To further compare the strongest SAC variant with the classical controllers, we performed a targeted statistical comparison using episode-level RMSE values. Welch two-sample tests showed that SAC achieved significantly lower RMSE than PID ($p < 0.001$), while its RMSE was not significantly different from proportional control ($p = 0.898$). SAC variants also produced the highest observed percentages of measurements within the $\pm 5\%$ tolerance zone. Therefore, although proportional control achieved the lowest MAE, SAC performed competitively across complementary control metrics relevant to maintaining deposition width within a narrow target band.}

\subsection{Simulation to Hardware Performance Comparison}
\textcolor{black}{
To quantify simulation-to-hardware performance without mixing simulation protocols or controller configurations, we compared each deployed reinforcement learning policy with its corresponding configuration in the delayed-and-noisy controller benchmark reported in Table \ref{tab:controller_ablation}. For SAC, the comparison uses the scalar width-ratio state with the pointwise absolute-error reward, which corresponds to the controller deployed during the physical experiments. The short-history and smoothness-aware SAC variants reported in Table \ref{tab:controller_ablation} were evaluated subsequently as simulation-only ablations and were not deployed during the hardware validation campaign. As expected, hardware errors are larger than the corresponding simulation errors because the physical extrusion process involves dynamics and sources of uncertainty that the simulator does not fully capture.} Nevertheless, all deployed reinforcement learning policies reduced hardware MAE relative to the no correction hardware baseline of $74.76 \pm 19.32~\mu$m.
\begin{table}[!htbp]
\centering
\textcolor{black}{
\caption{
\textcolor{black}{
Simulation-to-hardware performance comparison using controller configurations corresponding to those deployed in the physical experiments.}}
\label{tab:sim_to_hardware}
\resizebox{0.5\textwidth}{!}{%
\begin{tabular}{lccccc}
\hline
Policy & Simulation MAE & Simulation RMSE & Hardware MAE & Hardware RMSE & Hardware reduction \\
       & ($\mu$m) & ($\mu$m) & ($\mu$m) & ($\mu$m) & vs no correction \\
\hline
PPO & $21.59 \pm 0.21$ & $22.44 \pm 0.21$ & $43.53 \pm 6.45$ & $55.60 \pm 8.68$ & $41.77\%$ \\
\textcolor{black}{SAC} &\textcolor{black}{$8.23 \pm 0.11$} & \textcolor{black}{$11.81 \pm 0.17$} & $40.42 \pm 9.39$ & $53.52 \pm 11.45$ & 45.93\% \\
TD3 & $9.19 \pm 0.19$ & $12.12 \pm 0.19$ & $45.05 \pm 10.98$ & $58.13 \pm 15.80$ & $39.84\%$ \\
\hline
\end{tabular}
}
}
\end{table}
\subsection{Hardware Validation: Closed-loop Control in Real Prints}

\begin{figure*}
    \centering
    \title{Segmentation and Width Measurement Process}
    \includegraphics[width=\linewidth]{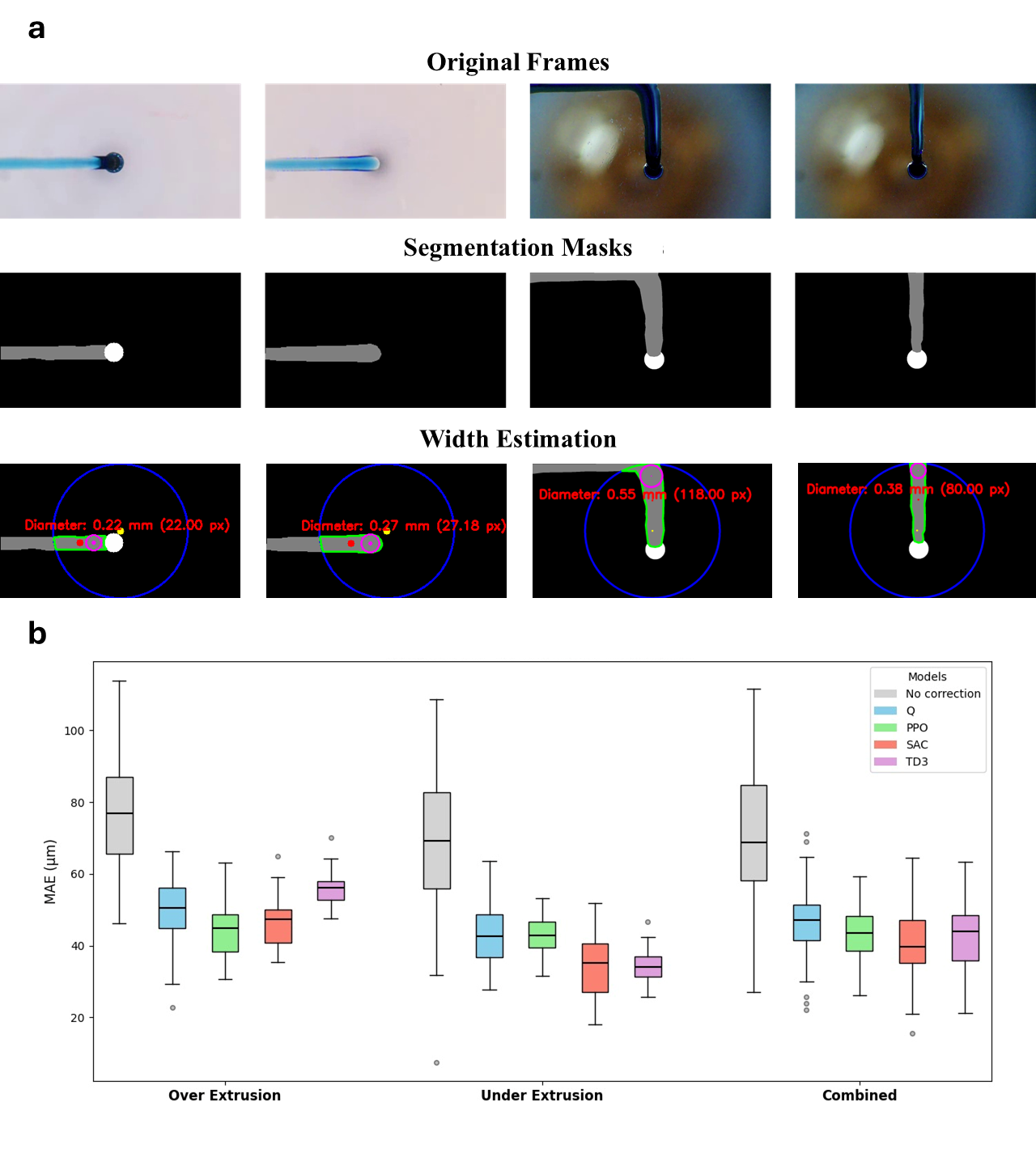}
    
    \caption{\textcolor{black}{Segmentation-based width estimation and hardware control performance. (a) Representative raw images, segmentation masks, and width measurements. (b) Hardware results for overextrusion, underextrusion, and combined tests, showing lower mean absolute error across all reinforcement learning controllers compared with the no-correction baseline.}}
    \label{fig:dataset}
\end{figure*}

To assess the real-world generalization of policies trained in simulation, we deployed them on a custom 3D printer system with closed-loop control using real-time camera-based width feedback. We deliberately introduced perturbed G-code segments to induce over- and under-extrusion faults. The controller dynamically adjusted the extrusion multiplier based on the most recent segmented width measurement to enhance print quality. Figure \ref{fig:dataset} shows the process for obtaining width values from live video, which is explained in detail in the Methods section \ref{sec:segmentation}. 
\textcolor{black}{
For the initial hardware validation, we used the scalar width-ratio state and pointwise absolute-error reward to maintain a compact and interpretable feedback loop directly coupled to the vision-derived deposition-width measurement. The hardware results represent the performance of the original embedded controller configuration and provide a basis for future development of richer temporal-state and reward formulations. The hardware experiments compared the deployed reinforcement-learning controllers against a no-correction baseline.}\\
\textcolor{black}{All hardware evaluations were performed using six independent print runs per condition, where each run represented a separate physical print rather than repeated measurements from the same print.} Values are reported as mean \(\pm\) standard deviation unless otherwise stated. Because the runs were independent, statistical comparisons between each reinforcement learning controller and the no correction baseline were performed using Welch two-sample tests. Multiple comparisons within each experimental group were corrected using the Holm procedure. Effect sizes were reported using Cohen's \(d\), with positive values indicating lower error for the reinforcement learning controller relative to the baseline.
\subsubsection{Establishing Acceptable Error Boundaries}

We selected error thresholds of ±5\%, ±8\%, ±10\%, ±12\%, and ±15\% to balance realistic bioprinting tolerances with achievable control precision. Tighter thresholds (e.g., ±5\%) are required for demanding biomedical applications, such as printing vascular structures or tissue scaffolds, where structural fidelity and dimensional accuracy are crucial for biological function and integration. In contrast, looser bounds (e.g., ±15\%) reflect non-critical components or early-stage prototyping scenarios, where slight deviations are acceptable as long as control remains smooth and continuous. This range enables us to systematically evaluate how each policy performs as flexibility increases, thereby highlighting trade-offs among precision, responsiveness, and stability.

Figure~\ref{fig:accuracies}a summarizes control performance across these predefined error zones for both over-extrusion and under-extrusion experiments. 
The numerical results supporting Figure~\ref{fig:dataset}b and Figure~\ref{fig:accuracies} are provided in Supplementary Table 1. \textcolor{black}{Supplementary Table 2 reports the mean and standard deviation of the proportions within the predefined tolerance zones across independent physical prints.}

Across both types of extrusion errors and all tolerance zones, RL-based controllers consistently outperformed the perturbed-print baseline. \textcolor{black}{In the strictest ($\pm5\%$) tolerance zone, the RL-controlled system increased
the proportion of in-tolerance measurements by 12 percentage points in the over-extrusion experiment, 30 percentage points in the under-extrusion experiment, and 19.5 percentage points overall when both results were combined.} \textcolor{black}{As the tolerance zones become more relaxed ($\pm10$--$15\%$), the RL-controlled prints show higher in-tolerance proportions than the no-correction baseline.} Baseline prints remain under 50\% accuracy even in the widest window of $\pm15\%$. By contrast, the RL-controlled system achieved up to 85\% accuracy in the under-extrusion experiment, highlighting the significant impact mid-print errors can have on print quality and underscoring the importance of developing closed-loop control systems that can respond to errors in real time. 

It is essential to note that errors can occur even before the fault is introduced in the G-code, due to the inherent instability of the bioprinting extrusion process. For example, the in-zone accuracy for the over-extrusion control in the $\pm15\%$ zone is below 50\% despite the fault only being injected halfway through the print. We also observe lower variability in the RL-controlled prints than in the no-correction baseline under the tested conditions. For example, for the combined results, the standard deviation of MAE decreased from $19.32\mu m$ for the no-correction baseline to $6.45\mu m$ for PPO. The controller can make minor micro adjustments throughout the printing process, resulting in improved consistency. These results show that the RL-based controller can reduce deposition error and recover from the induced extrusion disturbances evaluated in this study. The findings therefore support the feasibility of closed-loop vision-based RL control for maintaining deposition-width fidelity under the tested over-extrusion and under-extrusion conditions, while broader robustness remains to be established experimentally.

\subsubsection{Quantitative Performance Evaluation Across Error Zones}

In the over-extrusion experiment, the baseline exhibited an MAE of $80.95\mu m$. All RL models significantly reduced these errors; for instance, PPO achieved the lowest MAE of $44.81\mu m$ and RMSE of $57.96\mu m$, indicating superior precision in this scenario.
In the under-extrusion experiment, the baseline showed a MAE of $68.57\mu m$. Here, TD3 demonstrated exceptional performance with the lowest MAE of $34.72\mu m$, closely followed by SAC with an MAE of $34.94\mu m$. Across both combined over- and under-extrusion scenarios, SAC consistently presented the lowest overall combined MAE of $40.42\mu m$ and RMSE of $53.52\mu m$, underscoring its low average error across the two tested fault conditions.

\begin{figure*}[htbp]
   \centering
   \title{Closing the Loop: RL-Controlled Bioprinting Performance}
    \includegraphics[width=1\textwidth,keepaspectratio]{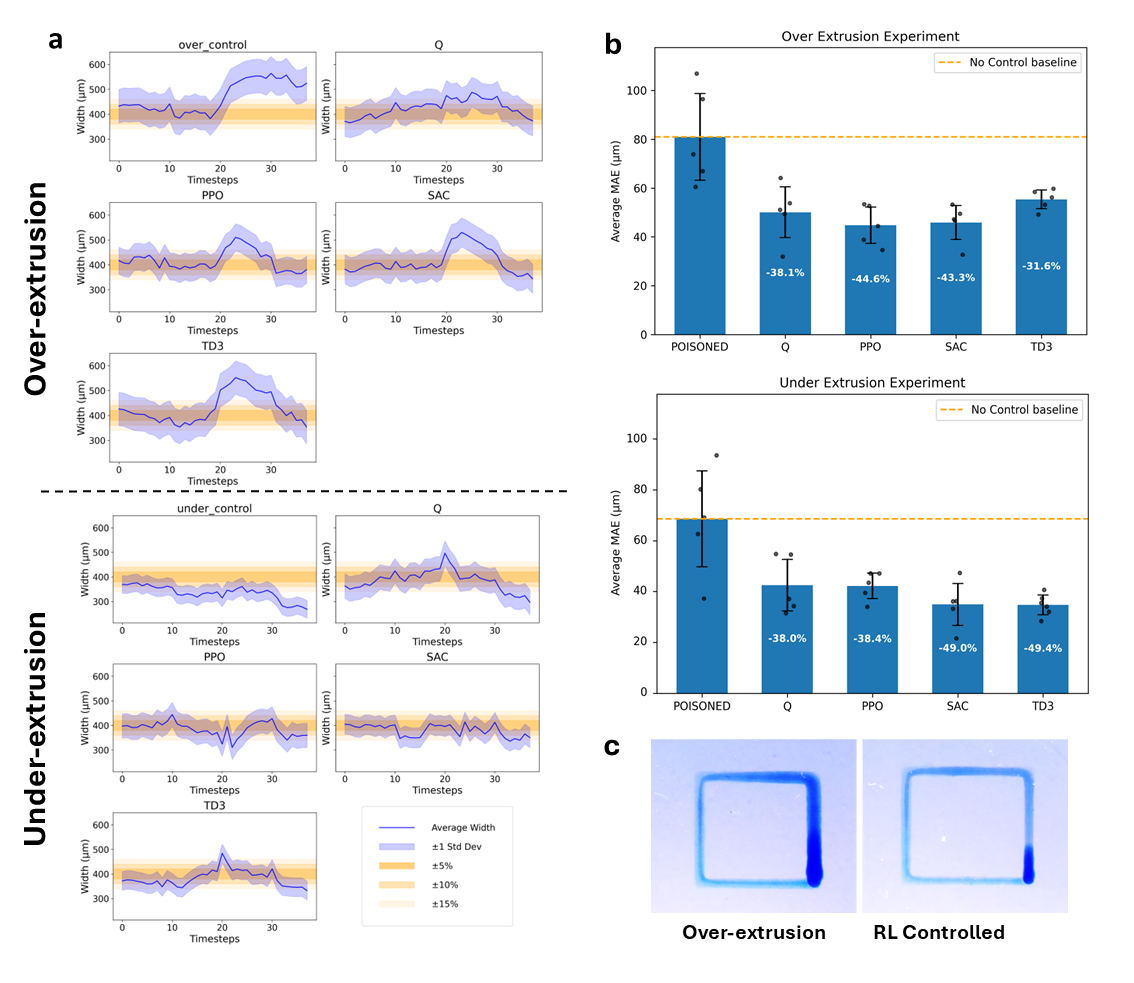}

    \caption{\textcolor{black}{Hardware validation of closed-loop extrusion control under induced over-extrusion and under-extrusion faults. (a) Time series of measured deposition width for the no correction baseline and RL controllers, Q learning, PPO, SAC, and TD3. Shaded blue regions show ±1 standard deviation around the mean width across print runs, while shaded orange bands indicate ±5\%, ±10\%, and ±15\% tolerance zones around the 400 µm target. (b) Average MAE for over-extrusion and under-extrusion experiments. Bars show mean MAE, error bars show standard deviation, black points indicate individual print runs, and percentages inside bars indicate MAE reduction relative to the no correction (poisoned) baseline. (c) Representative physical prints comparing an uncontrolled over-extrusion case with an RL-controlled print, showing improved strand uniformity under closed-loop control.}}
   \label{fig:accuracies}
\end{figure*}

In the over-extrusion experiments, while the perturbed baseline achieved only $26\%$ of measurements within the tight $\pm5\%$ error zone, the RL control system has substantially improved this, reaching up to $38\%$ within $\pm5\%$. Furthermore, PPO successfully kept $70\%$ of measurements within the $\pm15\%$ zone, indicating robust control and corresponding to a 29-percentage-point increase over the baseline. The real-time correction dynamics contributing to these high in-zone percentages are visually presented at the top of Figure \ref{fig:accuracies}(a). 

Similarly, in under-extrusion scenarios, where the baseline accuracy was only $13\%$ of measurements within $\pm5\%$, the RL models delivered notable improvements. TD3 achieved the highest accuracy in under-extrusion correction, maintaining 43\% of measurements within $\pm5\%$ and 85\% within $\pm15\%$, corresponding to increases of 30 and 38 percentage points, respectively, relative to the baseline and highlighting the control system's ability to handle under-extrusion errors. The bottom of Figure \ref{fig:accuracies} further illustrates how these models dynamically maintain extrusion within acceptable bounds in under-extrusion fault scenarios.

\begin{table*}[t]
\centering
\begingroup
\color{black}
\scriptsize
\caption{Statistical comparison of MAE between each reinforcement learning controller and the no correction baseline using six independent print runs per condition. CI denotes the 95\% confidence interval for the mean MAE. \(p_{\mathrm{Holm}}\) values are Holm corrected Welch test results. Cohen's \(d\) is reported relative to the no correction baseline.}
\label{tab:mae_statistics}
\resizebox{0.95\textwidth}{!}{%
\begin{tabular}{llcccc}
\hline
Exp. & Model & MAE ($\mu$m) & 95\% CI ($\mu$m) & \(p_{\mathrm{Holm}}\) & Cohen's \(d\) \\
\hline
Over & No correction & \(80.95 \pm 17.76\) & \(62.31, 99.59\) &  &  \\
Over & Q learning & \(50.10 \pm 10.40\) & \(39.19, 61.01\) & 0.0124 & 2.12 \\
Over & PPO & \(44.81 \pm 7.42\) & \(37.02, 52.60\) & 0.0112 & 2.66 \\
Over & SAC & \(45.91 \pm 6.98\) & \(38.58, 53.24\) & 0.0112 & 2.60 \\
Over & TD3 & \(55.37 \pm 3.83\) & \(51.35, 59.39\) & 0.0158 & 1.99 \\
\hline
Under & No correction & \(68.57 \pm 18.83\) & \(48.81, 88.33\) &  &  \\
Under & Q learning & \(42.49 \pm 10.12\) & \(31.87, 53.11\) & 0.0349 & 1.73 \\
Under & PPO & \(42.24 \pm 4.99\) & \(37.00, 47.48\) & 0.0349 & 1.91 \\
Under & SAC & \(34.94 \pm 8.20\) & \(26.33, 43.55\) & 0.0215 & 2.32 \\
Under & TD3 & \(34.72 \pm 3.87\) & \(30.66, 38.78\) & 0.0215 & 2.49 \\
\hline
Combined & No correction & \(74.76 \pm 19.32\) & \(54.48, 95.04\) &  &  \\
Combined & Q learning & \(46.30 \pm 10.95\) & \(34.81, 57.79\) & 0.0275 & 1.81 \\
Combined & PPO & \(43.53 \pm 6.45\) & \(36.76, 50.30\) & 0.0275 & 2.17 \\
Combined & SAC & \(40.42 \pm 9.39\) & \(30.57, 50.27\) & 0.0216 & 2.26 \\
Combined & TD3 & \(45.05 \pm 10.98\) & \(33.53, 56.57\) & 0.0275 & 1.89 \\
\hline
\end{tabular}%
}
\endgroup
\end{table*}

Considering the combined results, which provide an aggregate view across both over- and under-extrusion experiments, the perturbed baseline had $19.5\%$ of measurements taken \textcolor{black}{within the $\pm5\%$ tolerance zone and 44\% within $\pm15\%$. Among the RL models, SAC achieved 39\% within $\pm5\%$ and 76\% within $\pm15\%$, demonstrating the best performance across all tolerance zones.} The other models also achieved good results with Q-learning at 38\% and 69\% for the $\pm5\%$ and $\pm15\%$ zones, respectively; PPO at 35\% and 75\% for the same zones; and TD3 at 37\% and 76\% for the same zones. Overall, the RL control system consistently outperformed the baseline across all tolerance levels, with SAC demonstrating consistent performance across a variety of error zones, aligning with its strong overall performance in minimizing Mean Absolute Error as previously discussed.

Figure~\ref{fig:accuracies}b compares the average MAE achieved by each control policy relative to the no-control baseline across both over-extrusion and under-extrusion experiments. \textcolor{black}{All reinforcement learning models reduced MAE relative to the no correction baseline, with reductions ranging from 31.6\% to 49.4\%. These reductions were statistically significant under Holm corrected Welch two-sample tests using six independent print runs per condition, with large effect sizes across all comparisons (Table~\ref{tab:mae_statistics}).} Notably, SAC and TD3 achieve the most substantial improvements in the under-extrusion setting, reducing errors by nearly 50\%. In the over-extrusion case, PPO and SAC offer the largest improvements (44.6\% and 43.3\% reduction, respectively), highlighting their performance across the two tested fault scenarios. \textcolor{black}{ These results demonstrate reduced deposition-width errors under the two extrusion fault conditions evaluated in this study.}


\textcolor{black}{
Table~\ref{tab:average_correction_results} summarizes the observed correction measurement count for the reinforcement learning controllers under the tested extrusion disturbances. In the over-extrusion experiments, PPO achieved the lowest reported mean correction measurement count (7.40 $\pm$ 2.41 steps), followed by SAC (9.00 $\pm$ 1.41), Q-learning (9.40 $\pm$ 5.59), and TD3 (10.40 $\pm$ 1.14). These results describe the recovery behavior of the controllers within the present experimental protocol. Although the previous CNN-based controller~\cite{bioprint_cnn} also demonstrated extrusion correction, differences in experimental conditions and evaluation procedures prevent a direct quantitative performance comparison.}

\textcolor{black}{
For both over-extrusion and under-extrusion experiments, correction performance was evaluated using the recorded deposition width and extrusion factor measurements. The correction interval was determined by counting the logged measurements from the detected extrusion factor adjustment until the deposited width reached the predefined target tolerance range. These correction counts were obtained separately for each physical print and subsequently summarized for each controller and experimental condition.}

\begin{table}[t]
    \centering
    \caption{Correction counts following extrusion factor adjustments, calculated from physical print logs per condition.}
    \label{tab:average_correction_results}

    \begin{tabular}{@{}lcc@{}}
        \toprule
        \textbf{Model} &
        \textbf{Overextrusion} &
        \textbf{Underextrusion} \\
        \midrule

        PPO &$7.40 \pm 2.41$ \textcolor{black}{($n=5$)} & $4.20 \pm 3.03$ \textcolor{black}{($n=5$)} \\
        Q-lr &$9.40 \pm 5.59$ \textcolor{black}{($n=5$)} &$3.60 \pm 3.44$ \textcolor{black}{($n=5$)} \\
        SAC &$9.00 \pm 1.41$ \textcolor{black}{($n=6$)} &$1.60 \pm 0.89$ \textcolor{black}{($n=5$)} \\        
        TD3 &$10.40 \pm 1.14$ \textcolor{black}{($n=5$)} & $1.50 \pm 0.84$ \textcolor{black}{($n=6$)} \\

        \bottomrule
    \end{tabular}

    \vspace{2pt}
    \parbox{\columnwidth}{%
        \footnotesize
        \textcolor{black}{\textit{Note:} Six independent physical prints were conducted per condition. Each valid print contributed one integer correction count, representing the number of logged width measurements required to first reach the tolerance range following a detected extrusion factor adjustment. Values are reported as mean $\pm$ sample standard deviation, and $n$ indicates the number of valid recoveries included in each calculation. Prints without a detected extrusion factor adjustment or a subsequent return to the target tolerance range were excluded from the corresponding correction count statistics.}}
\end{table}

\textcolor{black}{
The shorter correction counts observed under under-extrusion may reflect differences in the initial width deviation, proximity to the tolerance boundary, and extrusion dynamics. Since correction was evaluated using logged measurements rather than elapsed time, these differences should not be interpreted as inherently faster controller responses.}

The efficacy of the closed-loop control system in producing high-fidelity physical prints is tangibly demonstrated by a direct visual comparison between an uncontrolled (baseline) over-extrusion print and an over-extrusion print controlled by the SAC reinforcement learning policy, as presented in Figure~\ref{fig:accuracies}c. On the left, the baseline print exhibits characteristic defects, including inconsistent line width and excess material accumulation from uncontrolled over-extrusion. In stark contrast, the print on the right, controlled by SAC, exhibits significantly improved uniformity and accuracy in line deposition, thereby largely mitigating over-extrusion artifacts. This qualitative assessment visually reinforces the quantitative improvements and the observed dynamic corrections discussed previously, providing visual validation of the system’s effectiveness in enhancing real-world print fidelity and bridging the gap between simulation and physical deployment.

\textcolor{black}{The previous CNN-based controller~\cite{bioprint_cnn} was developed on the same laboratory bioprinting platform, but the two studies were not evaluated under identical experimental protocols. Differences in the sensing pipeline, controller formulation, and evaluation procedures prevent a direct quantitative performance ranking between the two approaches. The comparison is therefore used here primarily to illustrate the methodological evolution of the platform: the earlier system used discrete image classification followed by predefined correction rules, whereas the present framework uses continuous segmentation-derived width measurements as feedback to a learned control policy.}

In terms of deployment, the lightweight MobileNetV3Small FPN segmentation model enables the perception-and-control pipeline to run on the Raspberry Pi 4B without an external computing workstation. Within the physical conditions evaluated in this study, the RL controllers responded to both induced over-extrusion and under-extrusion disturbances without retraining. These experiments demonstrate the feasibility of using continuous width-based feedback for fault recovery under the tested conditions. However, they do not demonstrate robustness to arbitrary material changes, unseen disturbance types, different nozzle geometries, or broader operating conditions, all of which require additional physical validation.


\section{Discussion}
\label{sec:discussion}

This study introduces a novel reinforcement learning-based extrusion control framework that leverages a lightweight vision-feedback loop. \textcolor{black}{Unlike the previous CNN-based control platform~\cite{bioprint_cnn}, the present framework integrates continuous segmentation-derived width feedback with reinforcement learning control on embedded hardware. The physical experiments demonstrate reduced deposition-width error relative to uncontrolled printing under the tested fault conditions.}
Our closed-loop control system can reduce both the direct and indirect costs associated with extrusion-based bioprinting. By minimizing geometric deviation through real-time feedback, the system increases the likelihood that a print will succeed and meet specifications, thereby reducing the number of failed prints. Our system addresses this by continuously adjusting the extrusion rate to maintain the deposition width at the target value, thereby preventing errors that could result in failed or unusable prints. The feedback-driven adaptability demonstrated here aligns with recent work by Rahav et al., who developed a multi-sensor origami platform for simultaneous mechanical and biochemical monitoring \cite{rahav2024multi}. Incorporating similar multimodal sensing into our RL framework could further enhance robustness and cross-material generalization.


A notable advantage of our approach is its ability to produce quantifiable, reproducible measurements of extrusion quality by leveraging real-time vision-based estimation of deposition width. While bioprinting literature often lacks consistent definitions of “successful” prints ~\cite{schwab2020printability}, our method facilitates objective performance tracking through in-tolerance rates and geometric error under controlled conditions. By linking controller actions with interpretable geometric feedback, the proposed framework provides a consistent basis for evaluating deposition accuracy and comparing control strategies under defined experimental conditions.


A key advantage of our control system is its ability to operate entirely on the same embedded device that controls the bioprinter. Unlike \cite{bioprint_cnn}, which relied on an external PC for inference, our architecture runs both the segmentation model and the RL agent on an embedded system, enabling autonomy without additional computational resources. This embedded deployment brings several essential benefits. First, it reduces system complexity and cost by eliminating the need for a separate control computer. Second, integrating perception and control on the same embedded device reduces reliance on communication with external computing resources. Third, it supports portability, making the system easier to integrate into compact, enclosed, or mobile printing platforms. This self-contained design also lowers the barrier to adoption across diverse environments, including educational labs, clinical settings, and distributed biomanufacturing scenarios where computing resources may be limited. By demonstrating that intelligent control can be achieved on low-cost embedded hardware, this work opens the door to more scalable and accessible implementations of adaptive bioprinting.
\textcolor{black}{The proposed control framework improves the consistency of extrusion-based bioprinting by reducing width error and increasing geometric consistency. This may support the development of more reliable tissue models for drug screening, disease modeling, and regenerative medicine research. However, the current study represents an initial step toward biomedical translation, and further validation with cell-laden materials, multilayer structures, and biological outcome measures is still required.}

\textcolor{black}{Regarding the limitations of the current system, the vision mechanism is only capable of planar, single-layer extrusion. It does not yet support multilayer constructs, where vertical accumulation, occlusion, and cumulative geometric error introduce additional challenges. The system also depends on reliable camera-based width estimation. Therefore, failure cases can arise when the segmented ink boundary becomes unreliable, including under strong lighting changes, low contrast or highly transparent inks, partial occlusion by the nozzle, or image artifacts near the region of interest. In these cases, the RL policy may receive an inaccurate width state and can issue an inappropriate extrusion correction. Additional planned stress tests include different ink colors, controlled changes in print speed, viscosity changes, partial clogging, and nozzle diameter changes, such as comparison between 200 \(\mu\mathrm{m}\) and 400 \(\mu\mathrm{m}\) nozzles.} \textcolor{black}{Another important limitation is that proportional and PID baselines were evaluated only in simulation. Consequently, the physical experiments establish that the deployed RL controller improves deposition-width control relative to no correction, but they do not establish an RL-specific advantage over classical feedback on hardware. A matched hardware comparison using the same width-feedback signal, control-update rate, action bounds, and disturbance protocol is required to determine whether reinforcement learning provides an advantage over conventional feedback control.}


\textcolor{black}{The present control frequency is appropriate for the tested extrusion-based bioprinting setup, where material flow and deposited width evolve on a slower timescale than image acquisition. However, faster manufacturing processes may require higher control frequencies, accelerated segmentation inference, or dedicated hardware acceleration.} Future work will extend the framework to support 3D printing by incorporating multi-layer perception and Z-axis-aware control policies. From a sensing perspective, we plan to integrate thermal feedback and additional modalities to enhance robustness against material variations. We also aim to improve visual segmentation through self-supervised learning techniques, enabling more consistent inference across inks and setups. From an algorithmic standpoint, upcoming work will explore the use of physics-informed neural networks to better model the underlying material and flow behavior during training. We also plan to investigate meta-learning and domain adaptation strategies to further improve generalization and reduce sensitivity to initialization conditions. These advances will enable the development of more intelligent, adaptable, and physically grounded bioprinting controllers capable of reliable performance in multi-layer, multi-material, and high-variability printing tasks.

\section{Conclusion}

This work presents a closed-loop bioprinting framework that integrates real-time computer vision with reinforcement learning to achieve adaptive control of extrusion-based fabrication. \textcolor{black}{In the combined hardware experiments, SAC reduced mean absolute extrusion error by 45.9\% relative to the no-correction baseline, while the largest single-condition reduction was 49.4\%, achieved by TD3 under under-extrusion conditions.} By operating entirely on embedded hardware, the architecture eliminates reliance on external computing, enabling portable, cost-efficient intelligent control. This low-cost, self-contained framework makes the system accessible for deployment in resource-constrained settings, reducing the barrier to adopting AI-driven process control. \textcolor{black}{These advances represent a step toward autonomous bioprinting systems capable of maintaining print fidelity under controlled process disturbances, while broader validation across materials, geometries, and operating conditions remains an important direction for future work.} The proposed vision and reinforcement learning loop may provide a basis for future closed-loop control studies in related extrusion-based processes using interpretable geometric feedback. Future work will extend this approach to multi-layer constructs, incorporate multi-modal sensing, and explore physics-informed reinforcement learning to enhance robustness and generalization.


\bibliographystyle{elsarticle-num}
\bibliography{cas-refs}

\end{document}